# Systematic lumbar vertebral trabecula assessment: micro photon-counting CT vs. clinical CT

Xinyu Song[1], Ping Wang[1,2], Ruipeng Zhang[1], Shenyan Zong[1], Tiantian She[1], Zhenzhen Cao[3], Dan Wang[1*], Yuehua Li[1,2]

[1]Institute of Diagnostic and Interventional Radiology, Shanghai Sixth People’s Hospital Affiliated to Shanghai Jiao Tong University School of Medicine, Shanghai, China

[2]Faculty of Medical Imaging Technology, College of Health Science and Technology, Shanghai Jiao Tong University School of Medicine, Shanghai, China

[3]Human Anatomy Lab, School of Basic Medical Science, Kunming Medical University, Kunming, China

*Xinyu Song and Ping Wang contributed equally to this study.*

** Corresponding author, Dan Wang.*

## Abstract

**Purpose** To quantify the gaps between clinical CT and photon-counting CT (PCCT) in lumbar vertebrae CT, and to identify candidate bridge metrics that explain these gaps and could calibrate clinically feasible CT.

**Materials and methods** Ten ex vivo upper lumbar vertebrae from the LumbarSR dataset were imaged with micro PCCT at 52.53, 105.06, and 210.12 µm, with virtual monoenergetic images (VMI) from 10 to 80 keV, and with clinical CT at 500 and 1000 µm. The 52.53 µm micro PCCT images served as the high-resolution reference (HRR). Four slices per vertebra were analyzed in a common ROI using trabecular morphometry, local structural descriptors, image quality metrics, and visual scoring.

**Results** Primary trabecular morphometric metrics differed across modalities (all $p < 0.001$). Relative to HRR, apparent trabecular thickness (Tb.Th) differences widened from 27.1% at 105.06 µm micro PCCT to 176.3% (500 µm) and 200.0% (1000 µm) clinical CT, while trabecular number (Tb.N) differences widened from 17.1% to 64.2% and 65.6%; the 210.12 µm micro PCCT lay between these ranges. Structural similarity decreased from 0.904 (SSIM) at 105.06 µm micro PCCT to 0.336 to 0.343 for clinical CT. Among VMI reconstructions, 40 keV showed the closest fidelity to HRR (SSIM 0.865). Candidate image quality bridge metrics, including local bone contrast variation, skeleton branch count, SSIM, gradient sharpness, and Tb.N, tracked the resolution dependent trabecular gaps across modalities.

**Conclusion** Spatial resolution strongly determines apparent trabecular size, number, and structural continuity, and clinical CT retains substantial residual gaps despite spatial alignment and common ROI correction. Candidate image quality bridge metrics may enable calibration of clinically feasible CT for quantitative assessment of vertebral bone quality.

# Background

Osteoporosis is largely asymptomatic and often diagnosed only after a fragility fracture [1], affecting approximately 200 million people worldwide [2]. Dual-energy x-ray absorptiometry (DXA) is the standard for diagnosis [3], but areal bone mineral density (BMD) does not fully capture bone quality [4], since vertebral strength depends on trabecular architecture as well as mineral content [5].

Quantitative CT (QCT) extends BMD assessment to volumetric analysis [6; 7], and routine clinical CT enables opportunistic vertebral evaluation [7]. Yet quantitative bone assessment is not widely adopted, mainly because clinical CT estimates gross density or attenuation [7; 8] but cannot resolve the fine trabecular structures that determine bone quality [9].

Trabeculae are commonly at the size of 100-200 µm [10; 11], which is below the spatial resolution of most conventional clinical CT vendors. Photon-counting CT (PCCT) is increasingly available and can approach a spatial resolution of approximately 200 µm [12; 13], bringing clinical CT closer to the trabecular scale. Nevertheless, this resolution still does not fully resolve individual trabeculae. Therefore, before clinical CT measures can be used confidently for trabecular level assessment, it is necessary to quantify how much trabecular morphology is preserved, altered, or lost compared with a high-resolution reference (HRR).

Micro-PCCT provides a practical reference for this type of validation [11]. The LumbarSR dataset reconstructed lumbar vertebrae at 105.06 µm, offering a scale close to trabecular resolution [11]. We established 52.53 µm micro-PCCT as the HRR and compared it with 105.06 µm and 210.12 µm micro-PCCT, virtual monoenergetic images (VMI) [14], and clinical CT at native and interpolated resolutions. VMI, sharing the same photon-counting acquisition, were included to test whether spectral reconstructions can help identify the gap between clinical CT and micro-PCCT. Our aim was a slice based, HRR calibrated framework that quantifies this gap and identifies image quality metrics measurable on clinical CT that could serve as bridges to vertebral bone quality and bone density, laying groundwork for future vertebral bone quality scoring and BMD analysis.

# Materials and methods

## Study Design and Specimens

This study was a secondary analysis of the LumbarSR dataset [11]; no additional specimens were collected. It was conducted in accordance with the Declaration of Helsinki and comparable ethical standards, and separate ethical approval was not required under current institutional policy.

The primary aim was to develop a systematic framework for assessing vertebral trabecular bone with micro-PCCT and to determine how trabecular measurements varied across spatial resolution, spectral reconstruction, and clinical CT conditions. We also quantified the residual gap between clinical CT and the HRR and asked whether conventional whole-volume assessment adequately represented local trabecular morphology, or whether slice-based analysis revealed additional differences.

Ten upper lumbar vertebrae from the LumbarSR were selected for analysis: 02, 04, 08, 11, 12, 13, 24, 25, 26, and 27.

## CT Acquisition and Reconstruction

All specimens had previously undergone paired scanning with conventional clinical CT and micro-PCCT [11]. Clinical CT was performed with a uCT 960 scanner (United Imaging Healthcare, Shanghai, China), and micro-PCCT was performed with a uCT microPCCT scanner (United Imaging Healthcare, Wuhan, China). Because the two acquisitions were obtained in separate scanning sessions, differences in specimen positioning and scanning direction were expected.

Clinical CT was acquired using optimized scanning parameters and reconstructed with a bone kernel at isotropic resolutions of 500 µm and 1000 µm. Micro-PCCT raw data were reconstructed at three isotropic resolutions: 52.53 µm, 105.06 µm, and 210.12 µm. Because the micro-PCCT detector records spectral information at multiple photon-energy levels, which may benefit trabecular assessment [14; 15], virtual monochromatic images (VMI) were reconstructed from 10 to 80 keV in 10 keV increments (Fig. 1).

The 52.53 µm micro-PCCT reconstruction was defined as the HRR because it provided the highest available structural representation of vertebral trabeculae. The 105.06 µm reconstruction served as the primary geometric reference for slice localization and cross-modality alignment.

## Image Calibration and Slice Selection

All images were reconstructed from the original DICOM data and standardized to a matched reconstructed field of view (FOV). Because the VMI were generated within an elliptical region of interest (ROI), this elliptical boundary served as the initial spatial reference for micro-PCCT slice generation. The same FOV constraint was mapped to the 52.53 µm, 105.06 µm, and 210.12 µm micro-PCCT datasets according to image geometry; the 52.53 µm data were not downsampled, and the 210.12 µm data were not interpolated.

Clinical CT datasets were aligned to the micro-PCCT coordinate framework using rigid registration [11; 16], followed by manual quality control and correction of orientation differences when necessary. Two clinical CT versions were retained. The interpolated version was resampled onto the 105.06 µm micro-PCCT grid for direct spatial comparison. For native clinical CT, the elliptical boundary was proportionally mapped to the clinical CT pixel grid.

Using the verified 105.06 µm micro-PCCT image as the reference, four slices were selected for each vertebra (Fig. 2): one axial slice, two coronal slices, and one midsagittal slice. These slices sampled both the vertebral body and posterior elements, with emphasis on trabecular regions suitable for morphometric analysis. Fifteen images were generated for each selected slice: four clinical CT images and 11 micro-PCCT images. Clinical CT included 500 µm and 1000 µm reconstructions in both interpolated and native forms. Micro-PCCT included the 52.53 µm, 105.06 µm, and 210.12 µm reconstructions, plus eight VMIs from 10 to 80 keV.

For quantitative analysis, all modalities were restricted to a common minimum ROI. For each case and slice, valid ROIs were mapped to the 105.06 µm reference grid and intersected to define a shared analysis region. This step minimized bias from differences in reconstruction FOV, incomplete native clinical CT ellipses, and modality image boundaries.

## Trabecular Morphometric and Structural Assessment

The primary aim was to assess vertebral trabeculae precisely and determine which modality could provide reliable measurements of trabecular size, morphology, and local structural preservation.

Within the common minimum ROI, primary trabecular morphometric parameters were calculated on the selected slices: bone area fraction, trabecular thickness (Tb.Th), trabecular separation (Tb.Sp), trabecular number (Tb.N), and edge density [17]. These measurements quantified apparent trabecular amount, size, spacing, network density, and boundary preservation.

Additional local structural descriptors were calculated to evaluate trabecular visibility and continuity beyond global morphometric values [18]: local bone contrast, mean local contrast, Laplacian sharpness, gradient sharpness [19], skeleton descriptors, and edge descriptors. SSIM derived spatial similarity maps [20] were used to characterize local structural agreement with the HRR.

The analysis comprised three imaging components. First, 105.06 µm and 210.12 µm micro-PCCT were compared with 52.53 µm micro-PCCT to evaluate the effect of reduced spatial resolution. Second, VMIs were analyzed as a spectral reconstruction subgroup within the micro-PCCT framework to determine whether monoenergetic energy level influenced trabecular measurement stability and local structural preservation. Third, clinical CT was evaluated as the clinically feasible condition: interpolated clinical CT images were used for strictly location-matched comparison, whereas native clinical CT images were used to assess intrinsic clinical CT performance.

## Volumetric vs. Slice Analysis

Volumetric 105.06 µm micro-PCCT measurements were included as a global reference because volumetric trabecular indices are commonly used to summarize vertebral microarchitecture [10]. These measurements were compared with selected-slice HRR measurements to determine whether global volumetric assessment and localized slice assessment yielded consistent conclusions. Slice based HRR measurements served as localized visual and quantitative references, whereas volumetric measurements provided an overall summary of vertebral structure [9].

## Image Quality, Visual Assessment, and Metric Families

Image quality descriptors were recorded as supportive technical context rather than primary trabecular endpoints. Image fidelity was assessed relative to HRR using mean absolute error (MAE), peak signal-to-noise ratio (PSNR), and structural similarity index (SSIM) [11]. Additional descriptors of noise, contrast, and texture [21] included entropy, estimated noise level, signal-to-noise ratio (SNR), contrast-to-noise ratio (CNR), root-mean-square contrast, and gray-level co-occurrence matrix (GLCM) features [22].

For candidate bridge metric screening, quantitative variables were grouped into metric families to improve interpretability. These families comprised primary trabecular morphometry, local structural descriptors, image quality descriptors, and other morphometric or texture descriptors. The grouping was used only for reporting and interpretation and did not alter the underlying statistical calculations.

Subjective visual assessment was performed independently by two mid-career radiologists, each with approximately 10 years of experience in musculoskeletal imaging, using 4-point Likert scales [23; 24]. The overall Likert scale (OLS) evaluated general diagnostic image quality as follows: 1, nondiagnostic; 2, poor; 3, good; and 4, excellent. The specific Likert scale (SLS) evaluated trabecular visibility and the ability to identify microfractures or other trabecular alterations. When the two readers differed by one category, the average score was recorded.

## Statistical Analysis

For each non-HRR modality, differences were calculated as the modality value minus the HRR value. Positive values indicated overestimation relative to HRR, and negative values indicated underestimation. Percentage differences and absolute differences were also calculated to describe proportional error and overall error magnitude, respectively.

For modality level statistical testing, one summary value per vertebra per modality was used for each metric. When a metric was measured on four slices, the slice values were averaged within each vertebra to avoid artificial inflation of the sample size. Continuous variables were expressed as mean ± standard deviation or median with interquartile range, as appropriate. Normality was assessed using the Shapiro-Wilk test. Differences across modalities were evaluated using repeated-measures analysis of variance or the Friedman test, as appropriate. When overall differences were significant, post hoc pairwise comparisons against HRR were performed with correction for multiple testing.

Candidate bridge metrics were screened at the slice level by testing their association with the mean absolute primary HRR gap across non-HRR images. Spearman correlation was used to rank candidate metrics, with false discovery rate correction applied across all screened metrics. We ranked the metrics by absolute Spearman correlation. Table 2 gives the ranks of the six candidates shown in Figure 5.

Agreement between visual readers was assessed using the intraclass correlation coefficient for absolute agreement. Associations between visual scores and quantitative metrics were assessed using Spearman correlation. A two-sided $p < 0.05$ was considered statistically significant.

# Results

The final selected-slices included 10 lumbar vertebrae and 4 slices per vertebra, yielding 600 aligned images. Across the 40 ROIs, the mean retained valid ROI fraction was 67.8%.

## Trabecular morphometry and HRR gap

Primary trabecular morphometric metrics differed across modalities ($p < 0.001$ for all metrics; Fig. 3; Table 1). In HRR images, the mean bone area fraction was 0.116, Tb.Th was 0.470 mm, Tb.Sp was 1.796 mm, Tb.N was 0.272/mm, and edge density was 0.044. Compared with HRR, 105.06 µm modality showed Tb.Th 27.1% different and Tb.N -17.1% different, whereas 210.12 µm modality showed Tb.Th 126.7% different and Tb.N -45.5% different. Native 500 µm and 1000 µm CT showed larger Tb.Th differences of 176.3% and 200.0%, respectively, and Tb.N differences of -64.2% and -65.6%, respectively (Fig. S1; Table 1).

Relative to HRR, Tb.Th, Tb.Sp, Tb.N, edge density, and SSIM differed for all core comparisons (adjusted $p = 0.027$). Bone fraction differed for 105.06 µm, 210.12 µm micro-PCCT, and VMI 40 keV (adjusted $p = 0.027$-$0.031$), but not for the clinical CT reconstructions (adjusted $p = 0.164$-$0.387$).

## Image quality descriptors and local grid evidence

Image quality metrics differed across modalities (Fig. 4). For image fidelity relative to HRR, 105.06 µm micro-PCCT showed the closest agreement (MAE = 0.032, PSNR = 22.63, SSIM = 0.904), followed by 210.12 µm modality (MAE = 0.058, PSNR = 18.27, SSIM = 0.809). Clinical CT showed lower structural similarity to HRR, with SSIM ranging from 0.336 to 0.343 and PSNR from 14.87 to 15.51.

VMI showed energy-dependence: VMI 40 keV had the closest image fidelity profile to HRR among the VMI images (MAE = 0.037, PSNR = 22.24, SSIM = 0.865), whereas VMI 10 keV and 80 keV showed lower SSIM values of 0.618 and 0.520, respectively.

Supportive noise, contrast, and texture descriptors did not uniformly favor a single modality. CNR was highest for VMI 40 keV and HRR micro-PCCT (4.894 and 4.809, respectively), whereas clinical CT CNR ranged from 3.560 to 4.021. Interpolated clinical CT showed very low estimated noise and high SNR, but these values should be interpreted as smoothing descriptors rather than direct evidence of improved trabecular fidelity. GLCM texture metrics also varied across modalities, with higher GLCM contrast in VMI 40 keV and 210.12 µm modality than in HRR, supporting their role as technical descriptors rather than standalone markers of trabecular accuracy.

Local bone fraction grid metrics were visually intuitive for regional trabecular heterogeneity, but they were weak bridge metrics after common ROI correction. The $4 \times 8$ and $8 \times 8$ grid mean/SD metrics ranked 37 to 47 among the screened candidates, with Spearman rho values from -0.109 to -0.031 and linear $R^2$ values no greater than 0.014.

### Bridge metric screening and visual translation

All 48 available candidate metrics were screened against the mean absolute primary HRR gap across non-HRR images (Fig. 5; Table 2). The six metrics shown were local bone contrast, SD (rho = 0.679, $q < 0.001$, $R^2 = 0.450$); Intensity SD (rho = -0.672, $q < 0.001$, $R^2 = 0.299$); Skeleton branch count (rho = -0.630, $q < 0.001$, $R^2 = 0.381$); SSIM vs HRR (rho = -0.584, $q < 0.001$, $R^2 = 0.378$); Gradient sharpness (rho = -0.583, $q < 0.001$, $R^2 = 0.252$); and Tb.N (rho = -0.568, $q < 0.001$, $R^2 = 0.212$).

These six metrics were visualized in the dual coronal slices (Fig. 6).

Several candidate metrics showed weak association with the HRR gap. Mean local contrast had almost no association (rho = -0.006, $R^2 < 0.001$). SNR also showed only a weak association with the HRR gap (rho = 0.106, $R^2 = 0.030$), despite being a common image quality descriptor.

### Visual scores and volumetric comparison

Reader agreement was high for both visual scales (ICC: OLS = 1.000; SLS = 0.888). SLS was negatively correlated with the mean absolute primary HRR gap (rho = -0.459, $p = 0.085$) and positively correlated with SSIM (rho = 0.634, $p = 0.011$). Volumetric 105.06 µm measurements differed from slice measurements, including higher bone fraction and higher Tb.N. Overall, the common ROI results showed that apparent trabecular size and structural visibility varied substantially with spatial resolution, and that selected local structural and image-quality metrics provided measurable bridge signals associated with the HRR gap.

## Discussion

This study developed an HRR-calibrated selected-slice framework for systematic vertebral trabecular assessment across clinical CT, micro-PCCT, and VMI reconstructions. The central finding was that spatial resolution strongly affected apparent trabecular size, local structural continuity, and similarity to HRR. Even after rigid alignment, manual quality control, and application of a common minimum ROI restriction, clinical CT showed substantial residual gaps from HRR. Lower-resolution micro-PCCT remained closer to HRR than clinical CT but still exhibited systematic deviations, particularly for Tb.Th and Tb.N.

These findings are relevant to BMD and bone quality assessment. Routine CT and PCCT may provide clinically practical information beyond DXA, but their usefulness for trabecular assessment depends on whether they preserve the structural features underlying bone quality. The present results suggest that clinical CT cannot be assumed to provide HRR-equivalent trabecular morphometry without calibration. Instead, structural error relative to HRR should be quantified before trabecular or BMD measurements are interpreted as accurate representations of vertebral microarchitecture.

### Common-ROI HRR Calibration

A major methodological challenge was that clinical CT, micro-PCCT, and VMI images did not share identical FOV, pixel grids, or valid image boundaries. This issue was especially important for native clinical CT, where the available image region did not always correspond to the elliptical reconstruction boundary used in micro-PCCT images. If each modality had been measured within its own ROI, the observed differences could have reflected inconsistent sampling regions [23] rather than true differences in trabecular depiction.

To reduce this bias, all slice-level analyses were restricted to a common minimum ROI. For each case and slice, valid ROIs were mapped to the 105.06-µm micro-PCCT reference and intersected to define a shared analysis region. Although this conservative approach excluded part of the available image area, it improved the spatial fairness of cross modality comparisons. Accordingly, the results should be interpreted as measurements within a shared valid region rather than as whole vertebra or full FOV measurements.

## Image Quality, VMI, and Trabecular Reliability

Image quality metrics provided useful technical context, but they did not fully explain trabecular measurement reliability [21,25]. Fidelity metrics such as MAE, PSNR, and SSIM showed that the 105.06 µm modality was closest to HRR, followed by the 210.12 µm modality, whereas clinical CT showed much lower structural similarity. These results support the expected hierarchy of spatial resolution [26] but also demonstrate that global image similarity alone is insufficient to describe trabecular preservation.

VMI showed energy dependent changes in similarity to HRR [15]. VMI at 40 keV had the most favorable fidelity profile among the VMI modalities [27], suggesting that spectral reconstruction may improve local contrast and structural visibility [13-15,24,27]. However, VMI optimization cannot replace spatial resolution: it may improve contrast or texture, but it cannot recover trabeculae that are not spatially resolved. Thus, VMI should be interpreted as an adjunctive diagnostic factor rather than a substitute for HRR.

Some supportive image quality metrics also require cautious interpretation. Interpolated clinical CT showed low estimated noise and high SNR, but this likely reflected smoothing introduced by interpolation rather than improved trabecular depiction [28]. Similarly, texture descriptors such as GLCM features varied across modalities [22], but higher texture contrast did not necessarily indicate more accurate trabecular morphometry. These observations reinforce that image quality descriptors should be interpreted together with structural metrics.

## Resolution Dependent Trabecular Bias

The primary morphometric results showed a consistent resolution-dependent bias. As spatial resolution decreased, apparent Tb.Th increased and Tb.N decreased [25]. This pattern is consistent with partial volume averaging [29] and structural merging, in which fine trabeculae and narrow trabecular spaces become blurred together and appear as fewer, thicker structures [30]. Edge density also changed substantially, indicating alteration of local boundary information.

The magnitude of this bias differed across modalities. The 105.06-µm modality remained relatively close to HRR but still overestimated Tb.Th and underestimated Tb.N. The 210.12 µm modality showed larger deviations, indicating that resolution near the current PCCT scale may improve trabecular visualization but still does not fully reproduce HRR morphology. Clinical CT showed the largest gaps, particularly for Tb.Th and Tb.N, despite alignment and common ROI restriction.

These findings help explain why routine volumetric BMD or bone quality assessment remains challenging [31]. Clinical CT may capture gross vertebral structure and attenuation, but limited spatial resolution can systematically alter apparent trabecular morphology. Therefore, CT-derived bone assessment should not rely solely on a global density or attenuation value when the clinical question involves trabecular structure.

## Bridge Metrics for Clinical Translation

Another purpose of this study was to identify metrics that may serve as bridge signals linking clinical images to HRR level trabecular assessment. The strongest candidate metrics included local bone contrast variation, intensity variation, skeleton branch count, SSIM, gradient sharpness, and Tb.N (Fig. 6). These metrics captured complementary aspects of trabecular visibility, including local contrast, edges, and continuity.

This is important for future BMD calibration. A useful bridging metric should have a plausible structural interpretation rather than only a statistical association with HRR error. Skeleton branch count reflects continuity or fragmentation of the visible trabecular network [18]. Gradient sharpness reflects edge preservation [32]. Local bone contrast variation reflects marrow-bone separation and local heterogeneity. SSIM reflects spatial similarity to HRR, while Tb.N directly describes apparent trabecular network density. Together, these metrics may help quantify how much trabecular information is preserved or lost in clinical CT.

The weaker metrics are also informative. Local bone fraction grid metrics were visually intuitive but ranked low in the metric screening, possibly because grid areal values may be enlarged by partial volume effects [29]. Mean local contrast and SNR also showed weak associations with the HRR gap. These findings indicate that intuitive or commonly used descriptors are not necessarily reliable markers of HRR trabecular accuracy. Future calibration models should therefore prioritize metrics that combine statistical association with clear image-structural meaning.

## Slice-Based and Volumetric Assessment

The relationship between slice-based and volumetric analysis is directly relevant to the broader DXA/QCT discussion. DXA provides a planar areal measurement [3], whereas QCT provides volumetric information [31]. However, the present results suggest that even within HRR, volumetric and selected-slice measurements are not fully consistent. Volumetric analysis summarizes the whole vertebra, whereas selected-slice analysis can expose local partial volume effects, trabecular discontinuity, and planar differences in trabecular depiction.

This does not invalidate volumetric assessment. Rather, it suggests that global and local metrics should be viewed as complementary, because fracture risk is not determined by areal BMD alone [4]. For future CT-based bone assessment, volumetric measures may provide overall structural context, while slice metrics may identify local measurement bias and help calibrate trabecular visibility. This combined strategy may be more informative than relying on a single global BMD or attenuation value.

## Clinical Implications

This study should be interpreted as structural validation rather than direct BMD modeling. It does not establish a clinical BMD or fracture-risk model [33]. Instead, it defines how clinical CT, micro-PCCT, and VMI images differ from HRR in their ability to depict trabecular morphology. This is a necessary step before trabecular or BMD indices can be translated into reliable clinical tools.

The findings suggest a potential translational pathway. HRR can define the structural reference; common ROI selected slice analysis can quantify modality gaps; bridge metrics can identify measurable signals associated with these gaps; and future studies can test whether these signals improve clinical CT or PCCT calibration for bone quality, BMD estimation, or relative risk assessment [33-35].

### Limitations

Several limitations should be acknowledged. This study included 10 ex-vivo lumbar vertebrae, which was suitable for controlled methodological validation but should be extended to larger and more diverse cohorts in future work. Because clinical CT and micro-PCCT were not acquired in the same session, registration, orientation correction, visual quality control, and common-ROI restriction were used to maximize comparability. The common ROI was intentionally conservative to ensure cross-modality fairness, so the results should be interpreted as ROI-based measurements rather than whole vertebra estimates. In addition, slice-based analyses depended on slice selection, and automated selection may further improve reproducibility. Finally, structural metrics can be influenced by image processing parameters; the same framework was applied consistently across modalities, and HRR micro-PCCT served as a high-resolution imaging reference rather than a histologic gold standard.

## Conclusions

Spatial resolution, rather than ROI definition alone, was the main source of residual differences in apparent trabecular size and structural continuity between clinical CT and the reference imaging. Local bone contrast variation, skeleton branch count, SSIM, gradient sharpness, and Tb.N captured these residual modality effects and therefore provide practical calibration targets for potentially translating clinical CT into quantitative vertebral bone quality and BMD assessment.

## Table 1. Core trabecular metrics and HRR gaps.

| Modality | Resolution (Add.) | Tb.Th, mm (gap%) | Tb.N, 1/mm (gap%) | Tb.Sp, mm (gap%) | Bone fraction (gap%) | SSIM vs HRR | OLS/SLS |
| --- | --- | --- | --- | --- | --- | --- | --- |
| Micro-PCCT | 52.53 µm (HRR) | 0.470 (Ref) | 0.272 (Ref) | 1.796 (Ref) | 0.116 (Ref) | 1.000 | 4.0/4.0 |
| Micro-PCCT | 105.06 µm | 0.587 (+27.1%) | 0.226 (-17.1%) | 1.999 (+11.2%) | 0.121 (+5.2%) | 0.904 | 4.0/4.0 |
| Micro-PCCT | 210.12 µm | 0.999 (+126.7%) | 0.146 (-45.5%) | 2.575 (+43.2%) | 0.137 (+22.6%) | 0.809 | 3.0/2.5 |
| Micro-PCCT | 105.06 µm (VMI 40 keV) | 0.523 (+11.7%) | 0.233 (-14.8%) | 1.977 (+9.8%) | 0.111 (-5.2%) | 0.865 | 4.0/4.0 |
| Clinical CT | 500 µm (native) | 1.154 (+176.3%) | 0.088 (-64.2%) | 3.256 (+85.6%) | 0.098 (-13.6%) | 0.336 | 2.0/1.5 |
| Clinical CT | 500 µm (interpolation) | 1.236 (+204.3%) | 0.113 (-55.9%) | 2.704 (+54.3%) | 0.141 (+33.8%) | 0.342 | 2.0/2.0 |
| Clinical CT | 1000 µm (native) | 1.243 (+200.0%) | 0.084 (-65.6%) | 3.418 (+95.2%) | 0.100 (-12.5%) | 0.337 | 2.0/1.5 |
| Clinical CT | 1000 µm (interpolation) | 1.316 (+225.3%) | 0.110 (-56.5%) | 2.816 (+62.6%) | 0.145 (+39.1%) | 0.343 | 2.0/1.5 |

Note. Add., additional information; CT, computed tomography; HRR, high resolution reference; OLS, overall Likert scale; PCCT, photon-counting CT; Ref, reference value; SLS, specific Likert scale; SSIM, Structural Similarity Index Measure; Tb.N, trabecular number; Tb.Sp, trabecular separation; Tb.Th, trabecular thickness.

## Table 2. Slice level candidate bridge metrics compared with HRR gap (n = 560).

| Rank | Candidate bridge signal | Metric family | Spearman rho vs mean absolute HRR gap | FDR q value | Linear $R^2$ |
| --- | --- | --- | --- | --- | --- |
| 1 | Local bone contrast, SD | Local structural descriptor | 0.679 | $<0.001$ | 0.450 |
| 2 | Intensity SD | Other morphometric descriptor | -0.672 | $<0.001$ | 0.299 |
| 3 | Skeleton branch count | Local structural descriptor | -0.630 | $<0.001$ | 0.381 |
| 4 | SSIM vs HRR | Image-quality descriptor | -0.584 | $<0.001$ | 0.378 |
| 6 | Gradient sharpness | Local structural descriptor | -0.583 | $<0.001$ | 0.252 |
| 7 | Tb.N | Primary trabecular morphometry | -0.568 | $<0.001$ | 0.212 |

Note. FDR, False Discovery Rate; HRR, high resolution reference; SD, standard deviation; SSIM, Structural Similarity Index Measure; Tb.N, trabecular number.

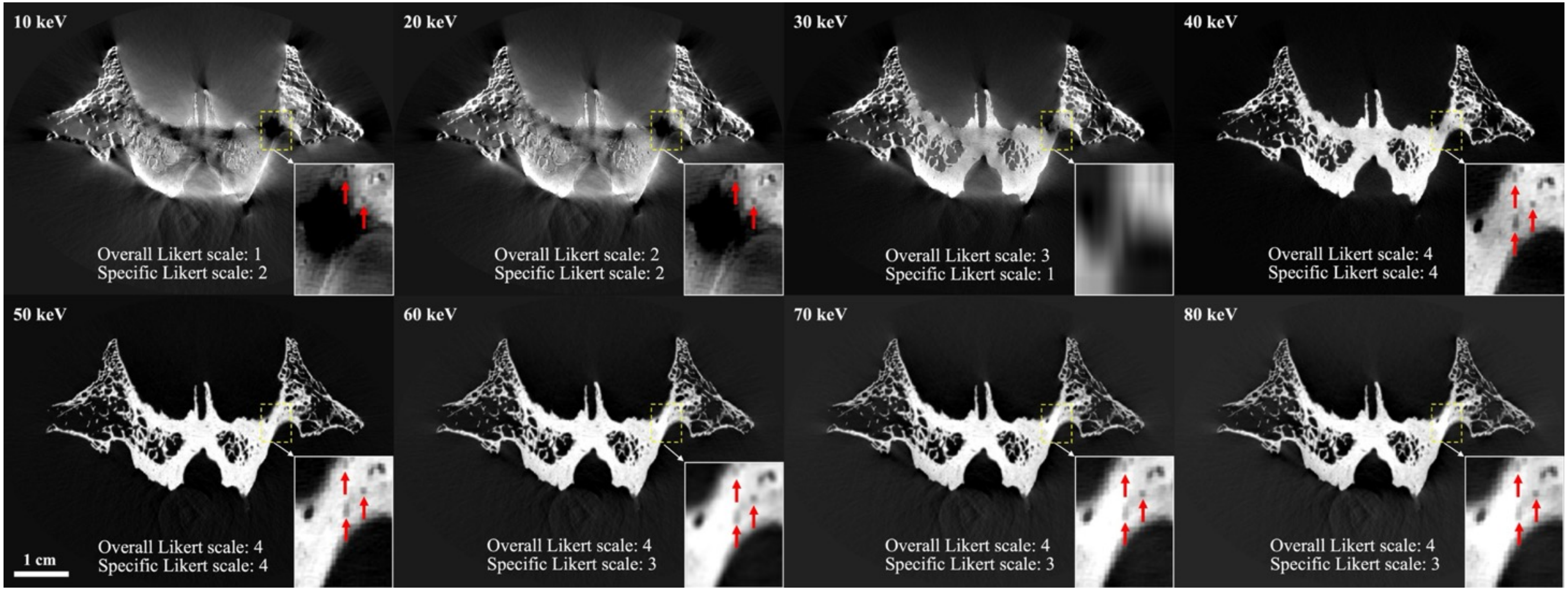

**Figure 1.** Virtual monoenergetic images at 10 to 80 keV. Yellow dashed boxes indicate the enlarged regions of interest, and red arrows highlight local trabecular details used for visual comparison. Overall Likert scale and specific Likert scale scores are shown in each panel to summarize diagnostic image quality and trabecular visibility, respectively. The scale bar indicates 1 cm.

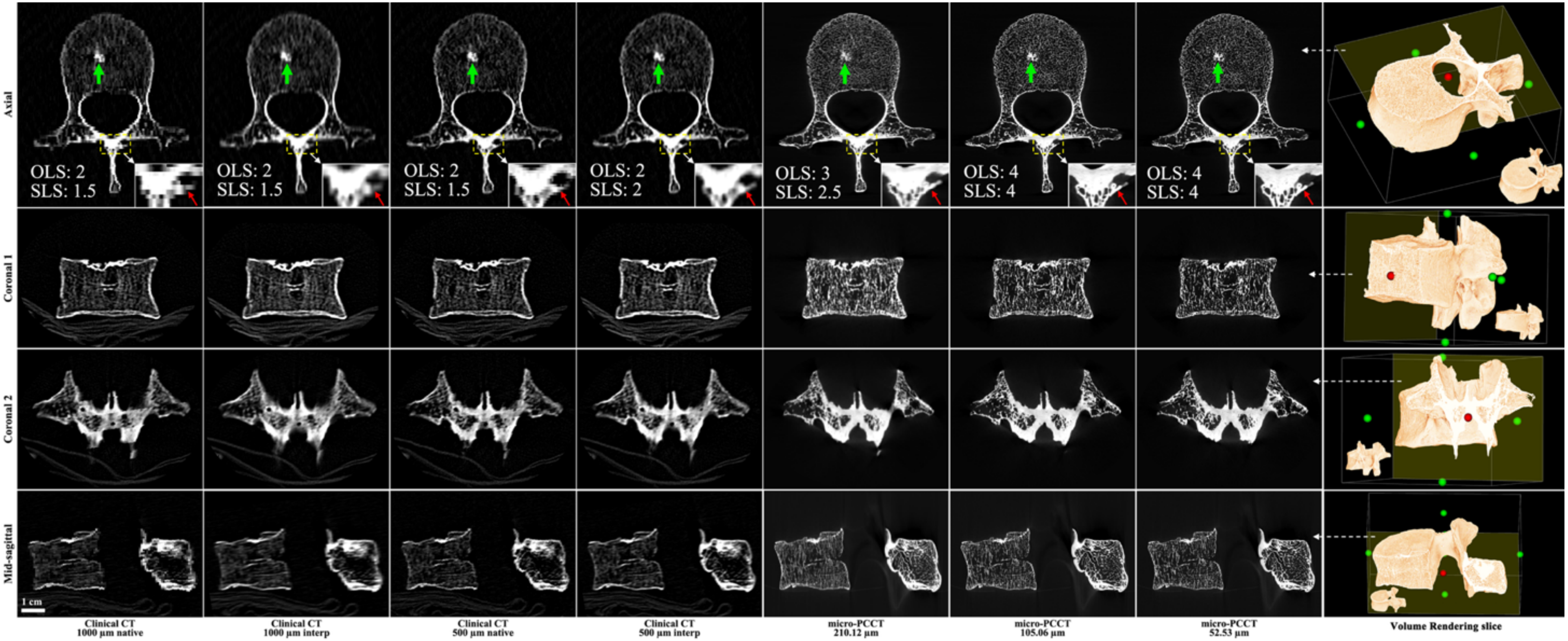

**Figure 2.** Selected slices from clinical CT and micro-PCCT reconstructions of the same specimen (LumbarSR_13). Four standardized slices were evaluated for each vertebra: one axial slice, two coronal slices, and one mid-sagittal slice. Columns show clinical CT (1000 µm, native resolution), clinical CT (1000 µm, interpolated resolution), clinical CT (500 µm native), clinical CT (500 µm, interpolated), micro-PCCT (210.12 µm), micro-PCCT (105.06 µm), and micro-PCCT (52.53 µm). The rightmost column shows volume rendering views illustrating the corresponding slice locations. Insets and arrows highlight local trabecular details for comparison across spatial resolutions. The green arrow indicates a thickened trabecula and the red arrow indicates osteoproliferation. The overall Likert scale (OLS) and specific Likert scale (SLS) indicate overall diagnostic quality and trabecular visibility scores, respectively. The scale bar indicates 1 cm.

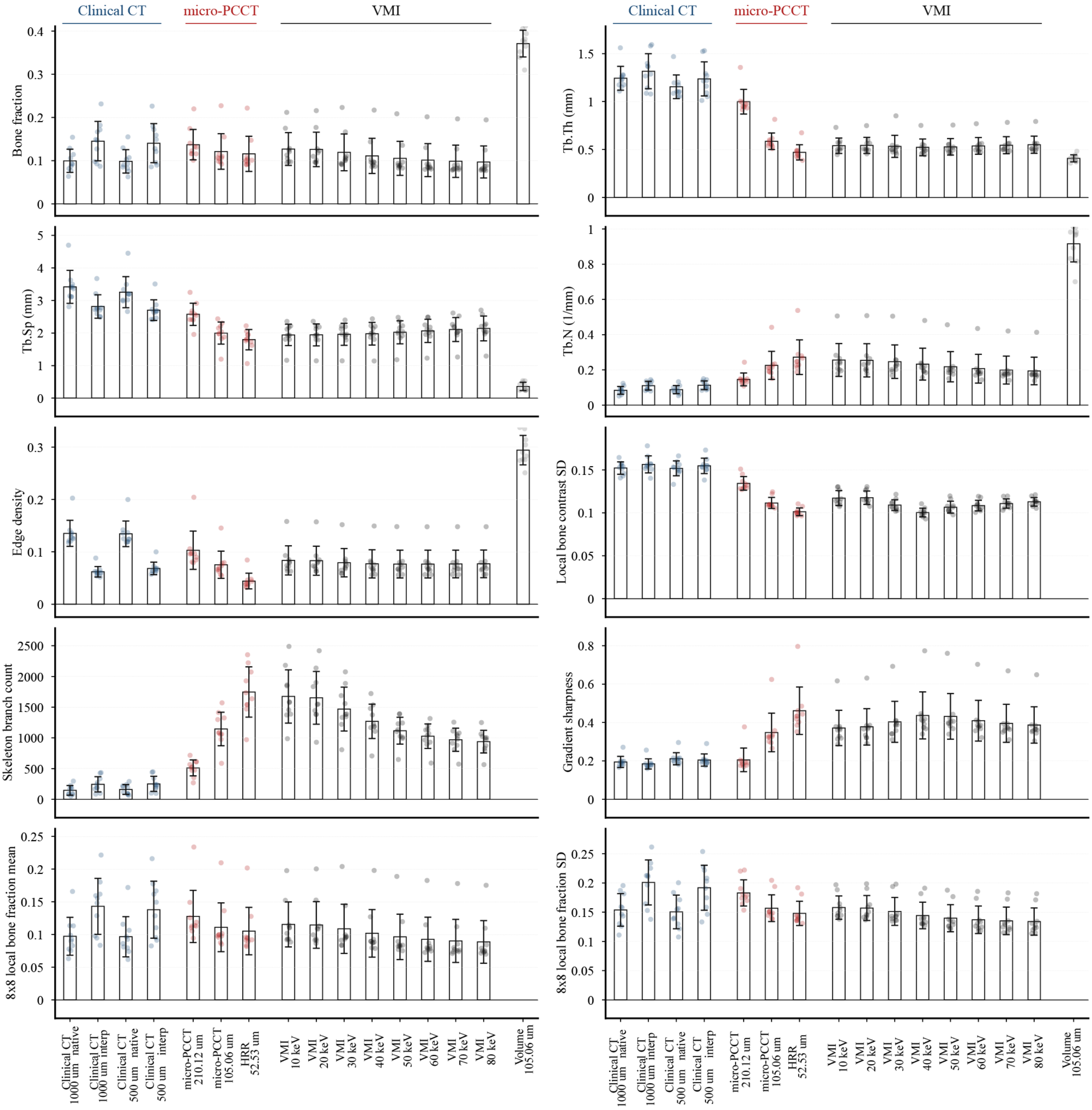

**Figure 3.** Primary trabecular morphometric and local structural metrics calculated within the common minimum ROI. Metrics include bone fraction, trabecular thickness (Tb.Th), trabecular separation (Tb.Sp), trabecular number (Tb.N), edge density, local bone contrast SD, skeleton branch count, gradient sharpness, and 8 × 8 local bone fraction mean and SD. Bars show modality mean values, error bars show standard deviation, and overlaid points show vertebra level values. Modalities are grouped as clinical CT, micro-PCCT, micro-PCCT VMI, and volumetric 105.06 µm micro-PCCT where applicable.

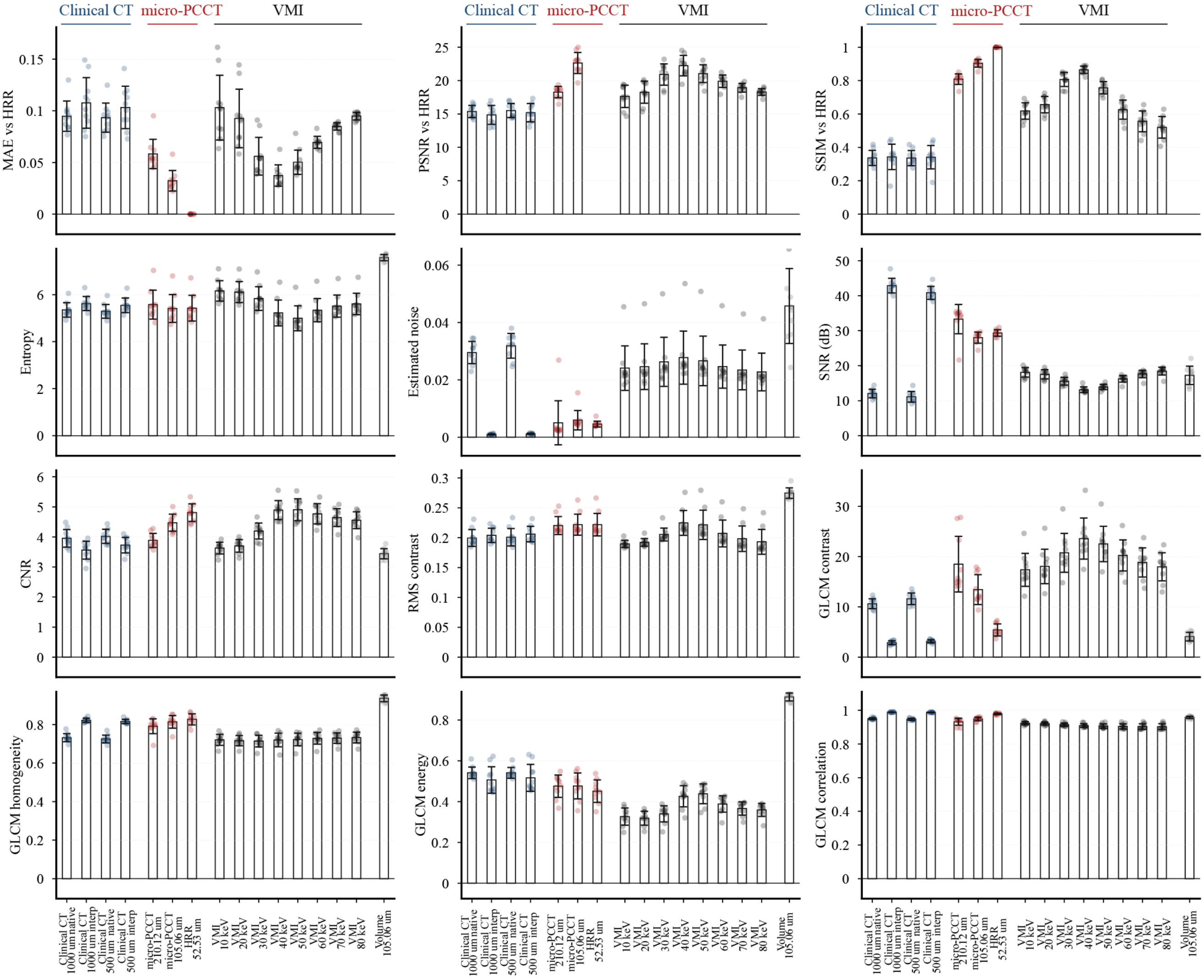

**Figure 4.** Supportive image-quality metrics calculated within the common minimum ROI. Metrics include mean absolute error (MAE) versus HRR, peak signal-to-noise ratio (PSNR) versus HRR, structural similarity index (SSIM) versus HRR, entropy, estimated noise, signal-to-noise ratio (SNR), contrast-to-noise ratio (CNR), root-mean-square (RMS) contrast, and gray-level co-occurrence matrix (GLCM) contrast, homogeneity, energy, and correlation.

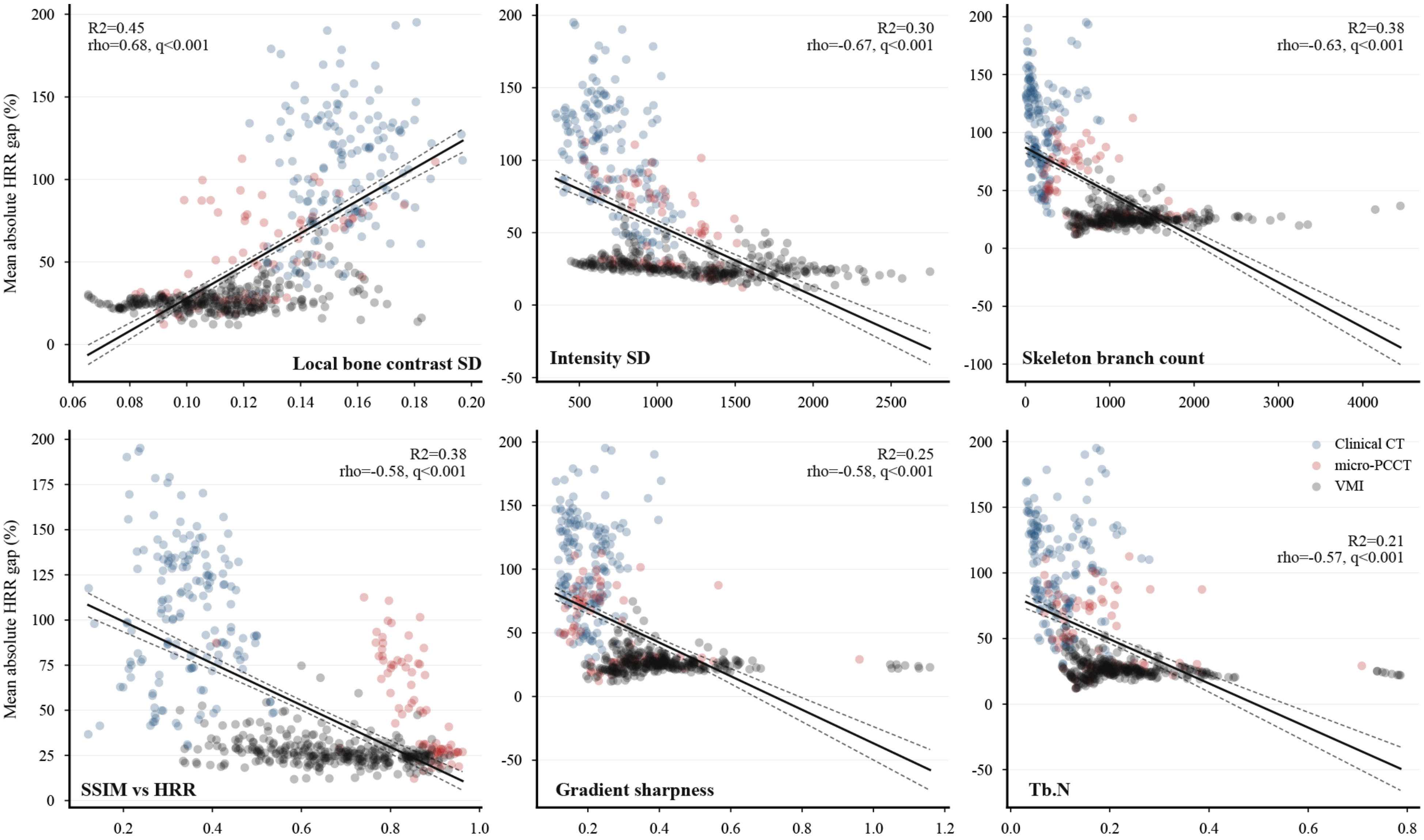

**Figure 5.** Six candidate bridge metrics associated with the mean absolute primary HRR gap. Scatter plots show slice-level associations across non-HRR images. The solid line represents the fitted linear trend, and dashed lines indicate the 95% confidence interval. Spearman rho, false discovery rate-adjusted q value, and linear $R^2$ are shown in each panel.

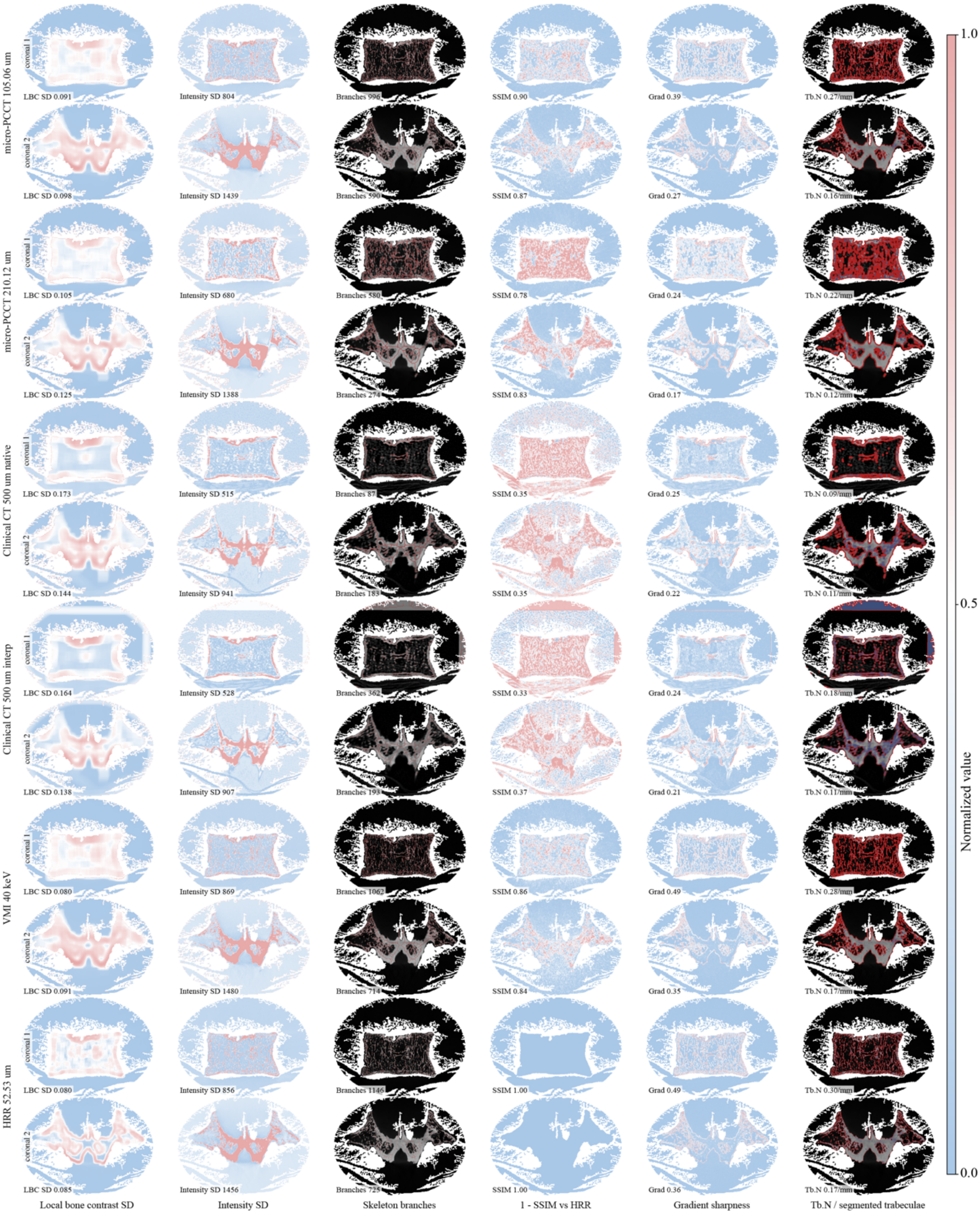

**Figure 6.** Visual translation of the six candidate bridge metrics in dual coronal slices. Rows show representative modalities, including micro-PCCT 105.06 µm, micro-PCCT 210.12 µm, clinical CT 500 µm native resolution, clinical CT 500 µm interpolated resolution, VMI 40 keV, and HRR micro-PCCT 52.53 µm. The visualization illustrates how the selected metrics correspond to local trabecular contrast, structural continuity, spatial similarity, edge preservation, and apparent trabecular network density.

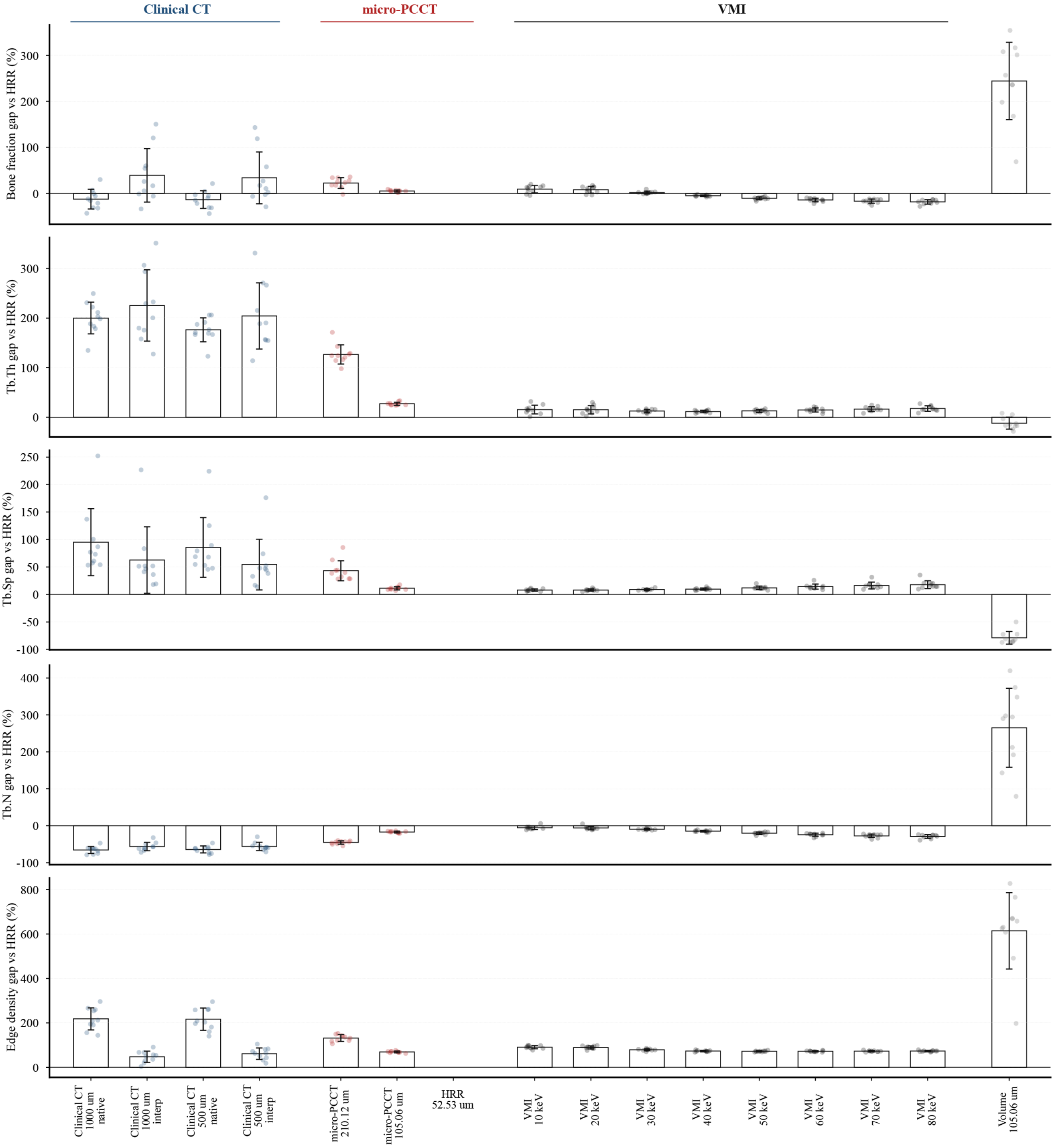

**Figure S1.** Percentage gaps in primary trabecular metrics relative to the high-resolution reference (HRR; 52.53 µm micro-PCCT). Positive values indicate overestimation relative to HRR, whereas negative values indicate underestimation. Metrics include bone fraction, Tb.Th, Tb.Sp, Tb.N, and edge density.